\documentclass{article}

\usepackage[final]{neurips_data_2024}

\usepackage[utf8]{inputenc} %
\usepackage[T1]{fontenc}    %
\usepackage{hyperref}       %
\usepackage{url}            %
\usepackage{booktabs}       %
\usepackage{amsfonts}       %
\usepackage{nicefrac}       %
\usepackage{microtype}      %
\usepackage{xcolor}         %
\usepackage{tabularx}
\usepackage{graphicx}
\usepackage{amsmath}
\usepackage{colortbl}
\usepackage{booktabs}
\usepackage{xcolor}
\usepackage{adjustbox}
\usepackage{natbib}
\usepackage{pifont}
\setcitestyle{numbers, square}
\setcitestyle{square}

\title{USCILab3D: A Large-scale, Long-term, Semantically Annotated Outdoor Dataset}

\author{
Kiran Lekkala\thanks{Equal Contribution.},\;
Henghui Bao\textsuperscript{*},\;
Peixu Cai,\;
Wei Zer Lim,\;
Chen Liu,\;
Laurent Itti
\\
  University of Southern California\\
  Los Angeles, CA 90089, USA \\
  \texttt{klekkala@usc.edu} \\
}

\begin{document}

\maketitle

\begin{abstract}
In this paper, we introduce the \textbf{USCILab3D dataset}, a large-scale, annotated outdoor dataset designed for versatile applications across multiple domains, including computer vision, robotics, and machine learning. The dataset was acquired using a mobile robot equipped with 5 cameras and a 32-beam, $360^{\circ}$ scanning LIDAR. The robot was teleoperated, over the course of a year and under a variety of weather and lighting conditions, through a rich variety of paths within the USC campus (229 acres = $\sim 92.7$ hectares). The raw data was annotated using state-of-the-art large foundation models, and processed to provide multi-view imagery, 3D reconstructions, semantically-annotated images and point clouds (267 semantic categories), and text descriptions of images and objects within. The dataset also offers a diverse array of complex analyses using pose-stamping and trajectory data. In sum, the dataset offers 1.4M point clouds and 10M images ($\sim 6$TB of data). Despite covering a narrower geographical scope compared to a whole-city dataset, our dataset prioritizes intricate intersections along with denser multi-view scene images and semantic point clouds, enabling more precise 3D labelling and facilitating a broader spectrum of 3D vision tasks. For data, code and more details, please visit our \href{https://sites.google.com/view/uscilab3d/}{website}.
\end{abstract}

\section{Introduction}

With the recent advancements in 3D vision techniques, the integration of three-dimensional perception has become integral to many interdisciplinary domains. Unlike the abundant resources available for 2D vision, the lack of comprehensive datasets for 3D vision poses a significant challenge to researchers. The progress in this field can be significantly propelled by leveraging large-scale datasets, which offer adaptability across a spectrum of downstream tasks.

In this paper, we present USCILab3D — a large-scale, long-term, semantically annotated outdoor dataset. USCILab3D comprises over 10 million images and 1.4 million semantic point clouds, rendering it suitable for a wide range of vision tasks.

Differing from smaller-scale semantic datasets or larger-scale undetailed ones, our dataset not only encompasses a wide array of outdoor multi-view scene images but also provides detailed semantic annotations, facilitating enhanced understanding and utilization of 3D perception techniques. Given the massive scale of our new dataset, as detailed below, we have thus far focused on leveraging the latest foundation models to compute detailed annotations. Our workflow using these models is detailed below.

\begin{figure*}[htbp]
    \centering
    \includegraphics[width=0.8\textwidth]{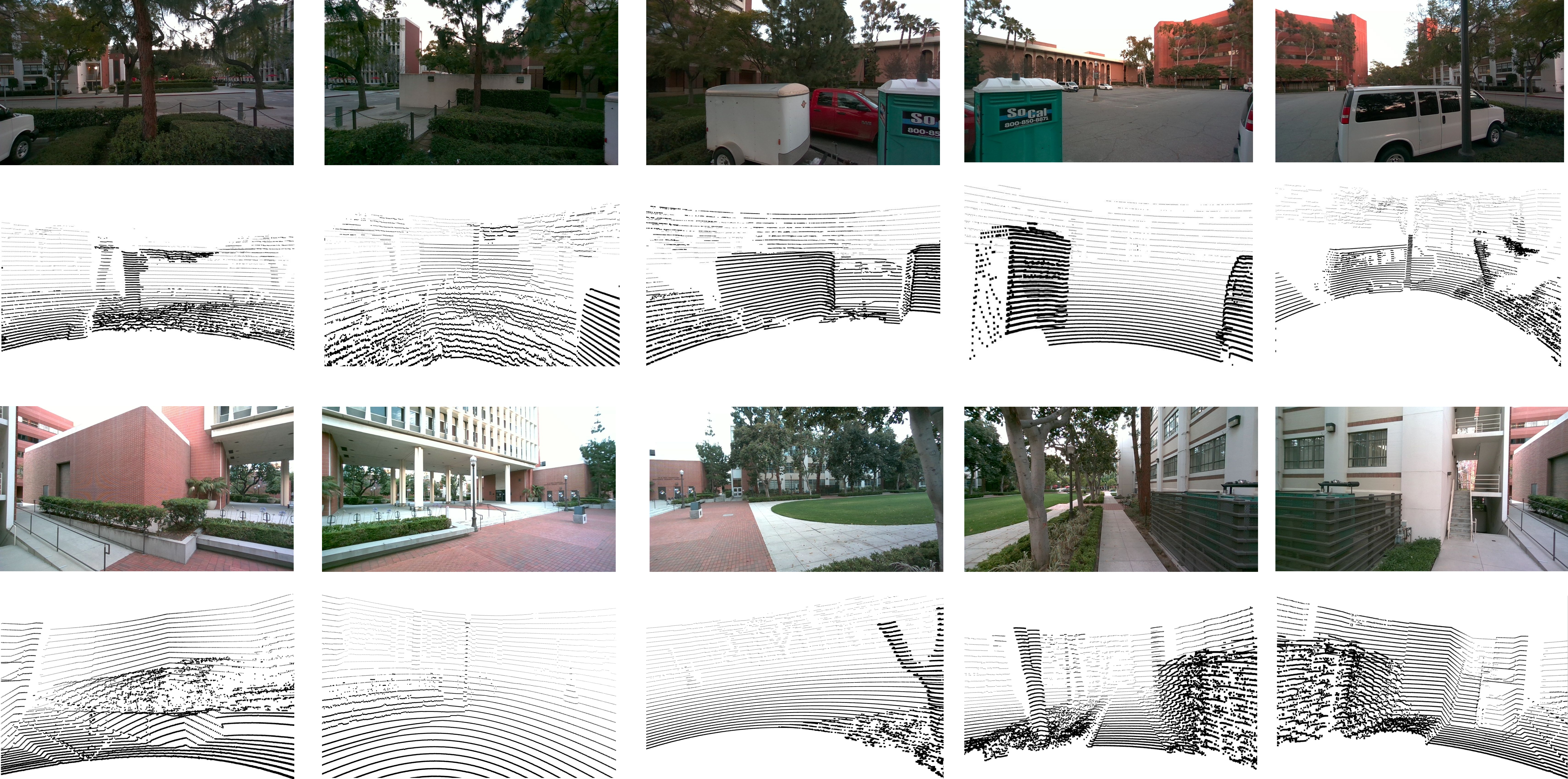}
    \caption{\textbf{Images with the respective 3D pointclouds} Our adjacent five cameras provide comprehensive coverage with overlap at the same timeframe, ensuring the captured information's redundancy. We also show the corresponding point cloud view for every image.}
    \label{fig:overlap}
\end{figure*}

\section{Related datasets}

Several large-scale scene datasets have been developed in recent years for indoor settings \cite{DBLP:conf/nips/RamakrishnanGWM21, DBLP:conf/iros/ShenX0MFWPBSTTV21, DBLP:conf/nips/RozumnyiPMNF23}. Additionally, several datasets have focused on outdoor city navigation\cite{DBLP:journals/corr/abs-1903-01292}. Furthermore, some datasets are generated using simulators \cite{DBLP:conf/corl/DosovitskiyRCLK17, DBLP:conf/fsr/ShahDLK17}. These attempt to solve the above problems, although presenting their challenges: While they offer controlled environments, there exists a noticeable gap in scene quality compared to real-world scenes.

\subsection{Multi-view datasets}
Multi-view scene datasets are typically used for novel view synthesis tasks with generative models such as Neural Radiance Fields (NeRF) \cite{DBLP:journals/corr/abs-2003-08934} and 3D Gaussian Splatting \cite{DBLP:journals/tog/KerblKLD23}. The LLFF dataset \cite{mildenhall2019llff} is an early multi-view scene dataset that includes both indoor and outdoor scenes, with fewer than 1,000 low-resolution images. The DTU \cite{DBLP:conf/cvpr/JensenDVTA14} and ScanNet \cite{DBLP:conf/cvpr/DaiCSHFN17} datasets contain between 30K and 2,500K images, but they are limited to indoor scenes. The ETH3D dataset \cite{DBLP:conf/cvpr/SchopsSGSSPG17} provides high-quality outdoor scenes but has sparse scans and fewer than 1,000 images. Tanks and Temples \cite{DBLP:journals/tog/KnapitschPZK17} addresses these limitations by offering 147,000 high-quality outdoor images, which are commonly used in novel view synthesis benchmarks.

\subsection{Scene datasets with semantic labels}
\textbf{Indoor datasets} Datasets like \cite{DBLP:conf/nips/RamakrishnanGWM21, DBLP:conf/iros/ShenX0MFWPBSTTV21} represent large-scale 3D reconstruction datasets tailored for research in indoor robotic navigation and scene understanding. Matterport \cite{Matterport3D} is a large-scale RGB-D indoor dataset containing 10,800 panoramic views from 194,400 RGB-D images of 90 building-scale scenes. However, this dataset is limited to indoor environments and offers only 20 labels for scene annotation. In contrast, our dataset encompasses approximately 10 million images and over 4000 labels, providing extensive coverage of outdoor scenes. Moreover, the inclusion of ground-truth point clouds in our dataset enhances the accuracy of alignment between 2D images and 3D annotations, surpassing the alignment capabilities of other datasets.

\textbf{Outdoor datasets} SemanticKITTI \cite{behley2019iccv} is a widely used dataset for semantic segmentation and scene understanding in outdoor environments. It consists of dense point cloud sequences collected by a mobile LiDAR scanner which is similar to us. However, SemanticKITTI's semantic annotations are confined to only 25 categories. In contrast, leveraging multimodal model outputs, our dataset enables the labeling of almost every element within the scene, providing a comprehensive understanding of outdoor environments.

Our dataset addresses the limitations of the above datasets by providing large-scale outdoor scenes with diverse weather and lighting conditions, along with various ground-truth semantic point clouds (Table \ref{tab:dts} and Table \ref{tab:dataset_comparison}). Leveraging multimodal foundational models, we accurately label 2D images and align them in 3D space, resulting in precise 3D annotations.
\newline

\begin{figure*}[htbp]
    \centering
    \includegraphics[width=\textwidth]{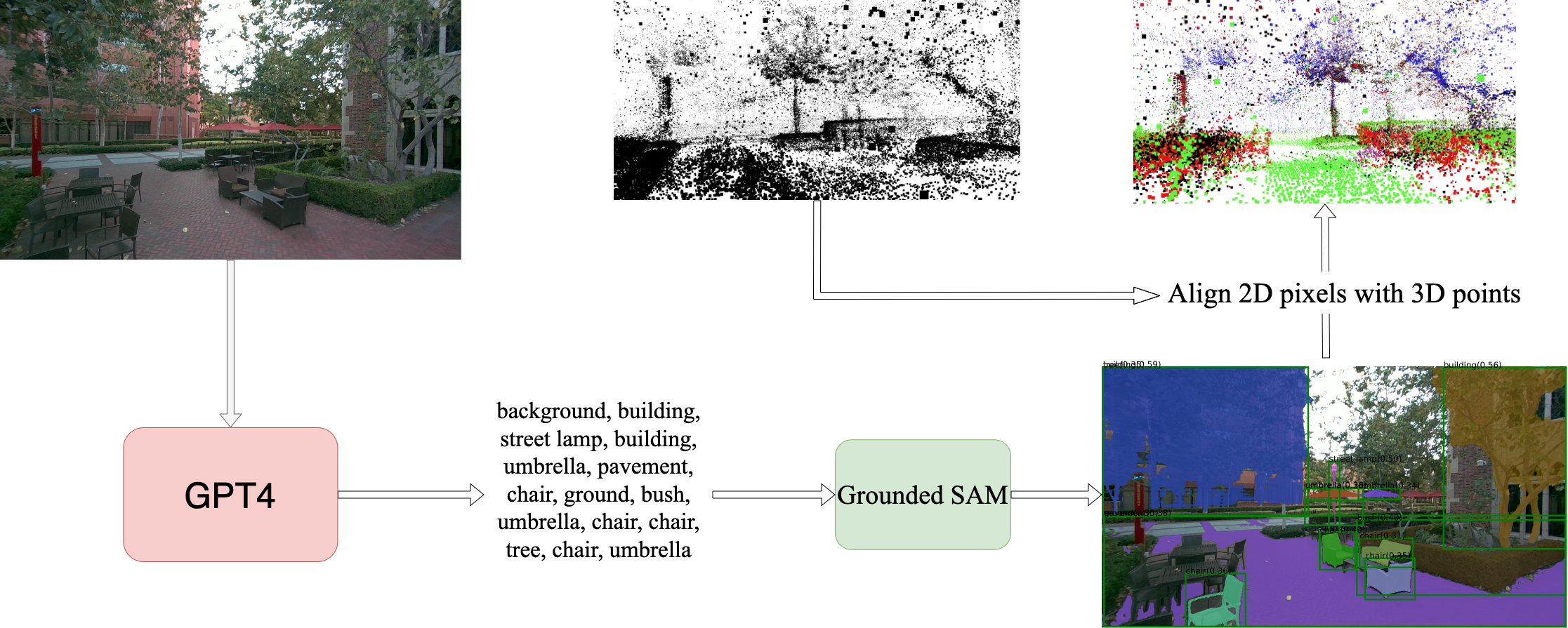}
    \caption{\textbf{The pipeline of our semantic annotations method} We use GPT4 and Grounded-SAM to create pixel-wise semantic labels and align the 2D and 3D points.}
    \label{fig:anotation}
\end{figure*}

\begin{table}[h]
\centering
\begin{tabular*}{\textwidth}{@{\extracolsep{\fill}} cccccc }
\hline
\textbf{Dataset} & \textbf{Frames} & \textbf{Indoor} & \textbf{Outdoor} & \textbf{LiDAR Point Cloud} & \textbf{Semantic} \\
\hline
LLFF\cite{mildenhall2019llff} & \textless{} 1K images & \ding{51} & \ding{51} & \ding{55} & \ding{55} \\
DTU\cite{DBLP:conf/cvpr/JensenDVTA14} & 30K images & \ding{51} &  \ding{55} & \ding{55} & \ding{55} \\
ScanNet\cite{DBLP:conf/cvpr/DaiCSHFN17} & 2,500K images& \ding{51} & \ding{55} & \ding{55}  & \ding{55} \\
Tanks and Temples\cite{DBLP:journals/tog/KnapitschPZK17}  & 147K images & \ding{51} & \ding{51} & \ding{55} & \ding{55} \\
ETH3D\cite{DBLP:conf/cvpr/SchopsSGSSPG17} & \textless{}1K images& \ding{51} & \ding{55} & \ding{55} & \ding{55} \\
Matterport3D\cite{Matterport3D} & 195K images & \ding{51} & \ding{55}  & \ding{55} & \ding{51} \\
Habitat\cite{DBLP:conf/nips/RamakrishnanGWM21} & - &  \ding{51} & \ding{55} & \ding{55}  & \ding{51} \\
iGibson\cite{DBLP:conf/iros/ShenX0MFWPBSTTV21} & - &  \ding{51} & \ding{55} & \ding{51} & \ding{51} \\
SemanticKITTI\cite{behley2019iccv} & 23K scans & \ding{55} & \ding{51}  & \ding{51} & \ding{51} \\
\hline
USCILab3d (ours) & 10M images & \ding{55} & \ding{51}  & \ding{51} & \ding{51} \\
& 1.4M scans &  &  & & \\
\hline
\end{tabular*}
\vspace{0.2mm}
\caption{Comparison of the existing datasets with our USCILab3D dataset.}
\label{tab:dts}
\end{table}

\begin{table}[h!]
    \centering
    \begin{adjustbox}{width=\textwidth}
    \begin{tabular}{ccccc}
        \hline
        \textbf{Dataset}  & \textbf{Point Clouds} & \textbf{Semantic Labels} & \textbf{Semantic classes} \\
        \hline
        nuScenes\cite{caesar2020nuscenesmultimodaldatasetautonomous}  & 390K & 31  & vehicle, human, animal, movable object, flat, static \\
        Waymo motion\cite{ettinger2021largescaleinteractivemotion} & 230K & 23  & Traffic Entities: Car, Truck, Bus, Motorcyclist, Bicyclist, Pedestrian, etc. \\
        SemanticSTF\cite{xiao20233dsemanticsegmentationwild}  & 2K & 21  & flat, construction, nature, vehicle, human, object \\
        WildScenes\cite{wildscenes2024}  & 12K & 15  & terrain, vegetation, object, structure, water, sky \\
        \textbf{USCILab3d (Ours)}  & 1.4M & 267  & \begin{tabular}{@{}c@{}}Vehicle, nature, human, ground, structure, street furniture, \\ architectural elements, signs and symbols, general objects, lightning\end{tabular} \\
        \hline
    \end{tabular}
    \end{adjustbox}
    \vspace{0.4mm}
    \caption{Comparison of Semantic Classes and Labels Across Existing Datasets and Our USCILab3D Dataset.}
    \label{tab:dataset_comparison}
\end{table}

\section{Dataset collection}
This section outlines our robot platform and data collection approach. Our robot, Beobot-v3, utilizes multiple cameras and a LiDAR sensor for simultaneous data capture. We collect data across the USC University Park campus and synchronize streams for analysis.

\subsection{Robot platform}
\begin{figure}[h]
    \centering
    \includegraphics[height=0.25\textheight]{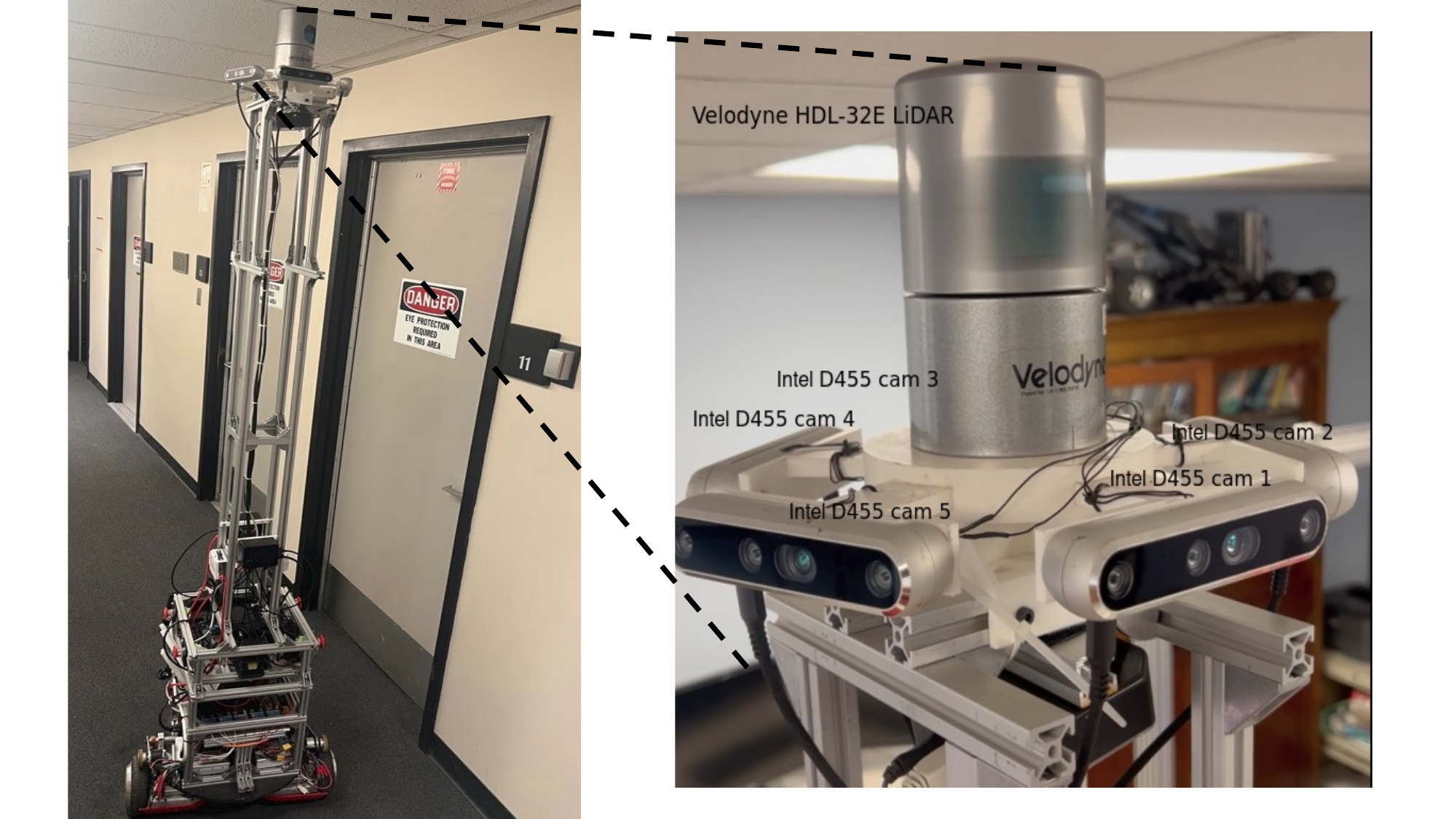}
    \caption{\textbf{Overview of the data collection robot and its hardware.} Beobot-v3 is a differential-drive, non-holonomic mobile robot, equipped with five Intel Realsense D455 cameras and one Velodyne HDL-32E LiDAR sensor used to collect the dataset.}
    \label{fig:robot}
\end{figure}

We build our robot Beobot-v3 to collect the dataset, as shown in Figure \ref{fig:robot}. We use five Intel Realsense D455 cameras and Velodyne HDL-32E LiDAR. The RGB images, featuring a field of view (FOV) of 90 × 65° and a resolution of 1280 × 720 pixels, are captured at a rate of 15 frames per second (FPS). Utilizing a 1 MP RGB sensor, these images ensure high-quality visual data acquisition. Furthermore, the LiDAR scans the environment at a rate of 10 Hz, capturing precise point clouds that complement the visual data. These point clouds offer comprehensive 3D spatial information essential for scene understanding and navigation tasks. Because of microcomputer's limit, camera 1 and LiDAR are controlled by one microcomputer, and other cameras are controlled by their own microcomputer. All microcomputers are controlled by a central computer, our data collection system orchestrates the simultaneous scanning and recording process. As the LiDAR initiates scanning, capturing a 360° view of the environment, the data is saved directly into the system and five cameras capture images in tandem, storing them in separate ROS bag files.

\subsection{Dataset collected over the entire USC campus}

Our dataset is meticulously collected across the entirety of the USC University Park campus. Spanning an expansive area of 229 acres (0.93 km²), the campus makes our dataset diverse. From the varied architecture of its buildings to the network of roads, stairs, trails, paths, gardens, and sidewalks, each corner offers a unique scene. By dynamically selecting its route, the robot explores the full extent of the campus' diverse terrain, from thoroughfares to hidden nooks, creating a rich variety of surroundings.

\begin{figure*}[htbp]
    \centering
    \includegraphics[width=.8\textwidth]{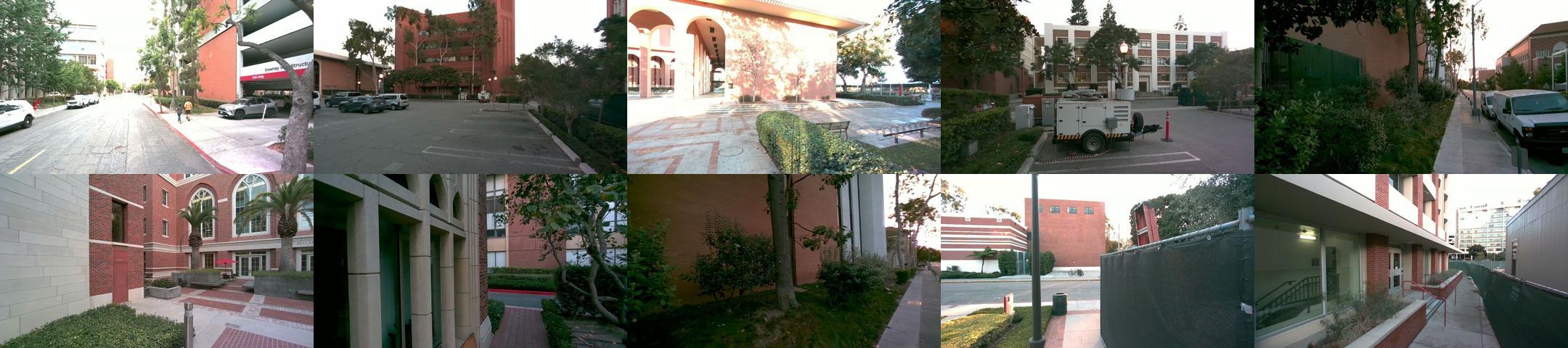}
    \caption{\textbf{Sample snapshots from our dataset of various daylight timings}. These are images obtained from randomly sampling across the entire dataset.}
    \label{fig:sample}
\end{figure*}

The data collection occurred in many daytime sessions, with a preference for sunrise or sunset periods to avoid crowds and mitigate harsh sunlight that could degrade image quality. However, a small portion of the captured images may still exhibit the effects of powerful sunshine. The sample images are shown in Figure \ref{fig:sample}.

Our data collection efforts span from March 11, 2023, to March 16, 2024, encompassing 12 months. Over this time frame, the environment undergoes dynamic changes, including variations in weather, seasons, and alterations to the campus landscape, such as ongoing construction projects. This deliberate scheduling ensures that our dataset encapsulates a diverse range of environmental scenarios, enriching the dataset with a wide array of conditions for robust training and evaluation of algorithms.

\subsection{Synchronization of cameras and LiDAR}
To address the synchronization issue between the LiDAR and cameras due to the control of different microprocessors, we implement a synchronization process. Given that the LiDAR operates on the same system clock as camera 1, we only need to synchronize the remaining cameras with camera 1. To achieve this, we employ a method based on feature detection and optical flow tracking. At the onset of each session, the scene remains static. Leveraging ShiTomasi corner detection \cite{DBLP:conf/cvpr/ShiT94}, we identify key features in the camera images. Subsequently, using the Lucas-Kanade optical flow algorithm, we track the movement of these features over consecutive frames. If the displacement of these features exceeds a predefined threshold, indicative of the robot initiating movement, we designate this time as the session's start time.

Once the start time is determined for camera 1, we synchronize the start times of the remaining cameras by aligning them with the start time of camera 1. This ensures temporal coherence across all camera feeds, enabling accurate alignment of the visual and LiDAR data streams. Through this synchronization process, we establish temporal consistency across all data sources, facilitating coherent analysis and interpretation of the collected data.
\newline

\subsection{Sensor calibration}

By aligning the coordinate systems of the Velodyne LiDAR and the camera, we ensure that the geometric transformation from 3D to 2D space is accurate. With this calibrated setup, we can assign semantic labels to the 3D points based on the information extracted from the images. The accurate alignment between the Velodyne-frame and camera-frame ensures that the projected points correspond to the correct regions in the images, enabling us to leverage the semantic information obtained from the images to label the 3D points accurately.

To obtain the pose transformation between images and point clouds, we use a 1m $\times$ 1m checkerboard as a calibration target for sensor alignment. Leveraging the MATLAB calibration toolbox, we apply the Line and Plane Correspondence method \cite{zhou2018automatic} to refine sensor alignment and calibration with high precision. In this approach, we treat edges in 3D as contours (C) and planes (a), while lines (L) in 3D space are characterized by points within the same plane (a). This framework integrates point-to-line, point-to-plane, and direction/normal-based adjustments, ensuring accurate alignment across sensors.

\section{Dataset annotation}
In this section, we describe methods used as part of the pipeline for our semantic annotations of 3D point clouds. A high-level overview is shown in Figure \ref{fig:anotation}.

\subsection{GPT4-based candidate labels and clustering}
We use GPT-4 \cite{achiam2023gpt} to detect the semantic labels in an image. Since images are obtained at 15Hz and the robot moves at a velocity close to 1 m/s, it is redundant and expensive to query the semantic labels for all images through GPT-4 model. Given that the image frequency is 15Hz, for about every 225 images from one camera, we extract the the images of five cameras at that time. Given that the camera records at 15Hz, a 15-second interval of movement (typically less than 12 meters) ensures a small scene variation.

We then pass these 5 images to GPT-4, and prompt it to estimate the semantic labels of the images using the following prompt \textit{"List every possible semantic class that exists in the scene. List only the names and nothing else."} After standardizing and filtering the output, we obtain a total of 4162 labels. But  most  labels are meaningless or have similar meaning. We then again use GPT-4 to perform clustering and categorization on the estimated semantic labels.

After removing the meaningless labels and merging semantically equivalent labels, we obtained  257 unique labels. Then, for all images we asked GPT-4 to extract objects from the image again, now with prompt is \textit{"I will give you a list of semantic class, list every possible semantic class that exists in the scene. List only the names and nothing else, split by comma."} This yields the final label list for each image.

\begin{table*}[h]
\centering
\resizebox{\textwidth}{!}{%
\begin{tabular}{@{}l l@{}}
\toprule
\textbf{Category} & \textbf{Elements} \\
\midrule
Vehicle & vehicle, bicycle, van, truck, motorcycle, golf cart, bus, car, skateboard \\
Nature & sky, grass, tree, shrub, shrubbery, hedge, trunk, tree trunk, green area, birds, bush, yard, plant \\
 & sun, palm, rock, soil, leaf, leaves, water, flower, branch, bushes, vegetation, bird, ivy \\
Human & person, hand \\
Ground & pavement, curb, gravel, rail, sidewalk, street, walkway, floor, road, pedestrian walkway,  crosswalk \\
 & ramp, garden, ground, pathway, paving stone, golf course, parking lot, drainage grate, mulch \\
 Structure & monument, structure, courtyard, fountain, public space, construction, emergency station \\
 & ceiling, fence, gate, wall, balcony, container, stadium, lattice, shed, house, construction\\
 & pipe, roof, building, sports field, campus, toilet, baseball field, architecture \\
 & site, parking structure, garage, scaffolding, archway, call station \\

Street Furniture & bench, pole, feeding station, patio, handicap, barrier, hydrant, construction cone, construction barrier \\
 &  lamp post, lamp, trash can, recept, sign, parking meter, public art, statue, sculpture \\
 &  bollard, bus stop, park bench \\
Architectural Elements & drain cover, manhole cover, vent, air vent, arch, sill, doorway, baluster, security camera, electric box \\
& corridor, stair, ventilation grill, door handle, entrance, post, air unit, pillar, balustrade, handrail \\
& window, door, elevator, gutter, bleachers, tank, generator, utility meter \\
General Objects & umbrella, table, chair, stroller, furniture, board, bottle, canopy, outdoor gear, advertisement, station \\
& pot, rack, flag, locker, ladder, garbage, bulletin board, pallet, planter,  equipment, tent, base, hat \\
& curtain, blinds, cardboard, box, tire, wheels, bag, bed, frame, bucket, painting, poster , machine\\
Signs and Symbols & shadow, reflection, traffic cone, parking space line, space line, road marking \\
& parking symbol, stop sign, street sign, road sign, symbol, plaque, banner, graffiti, waste container \\
& signboard, security camera, camera, warning sign, fire safety sign, transportation sign \\
& handicap sign, closed sign, exit sign, parking sign, reservation sign, rec sign \\
Materials & concrete, brick, construction materials, stone, wood, plastic, metal, glass, iron, materials \\
Lighting & outdoor lighting, light, street light, indoor light, lantern, sunlight, shade \\
Miscellaneous & cover, trash, outdoor, chain, unit, security, exterior, fire, electric, meter, lettering, phone, debris, railway \\
& text, potted, space, portable, cone, stlight, cross, marker, grate, blea, stoller, units, picnic, electrical \\
& cable, basin, pavilion, ster, bal, field, curve, bod, bay, pal, firent, box, exit, baseball, image, rec, sports \\
& public, piping, grill, guttering, utility, call, case, recacle, gut, hydra, air\\
& line, tile, cardboard, patch, reservoir, valve \\
\bottomrule
\end{tabular}
}
\caption{\textbf{Clustering of the semantic labels.} We use GPT-4 to cluster 267 labels into 12 categories using the prompt "Could you help me classify by following category: Vehicle, Nature, Human, Ground, Structure, Street Furniture, Architectural Elements."}
\label{tab:category}
\end{table*}

\subsection{Grounded-SAM masks on pixel space}
\begin{figure*}[htbp]
    \centering
    \includegraphics[width=\textwidth]{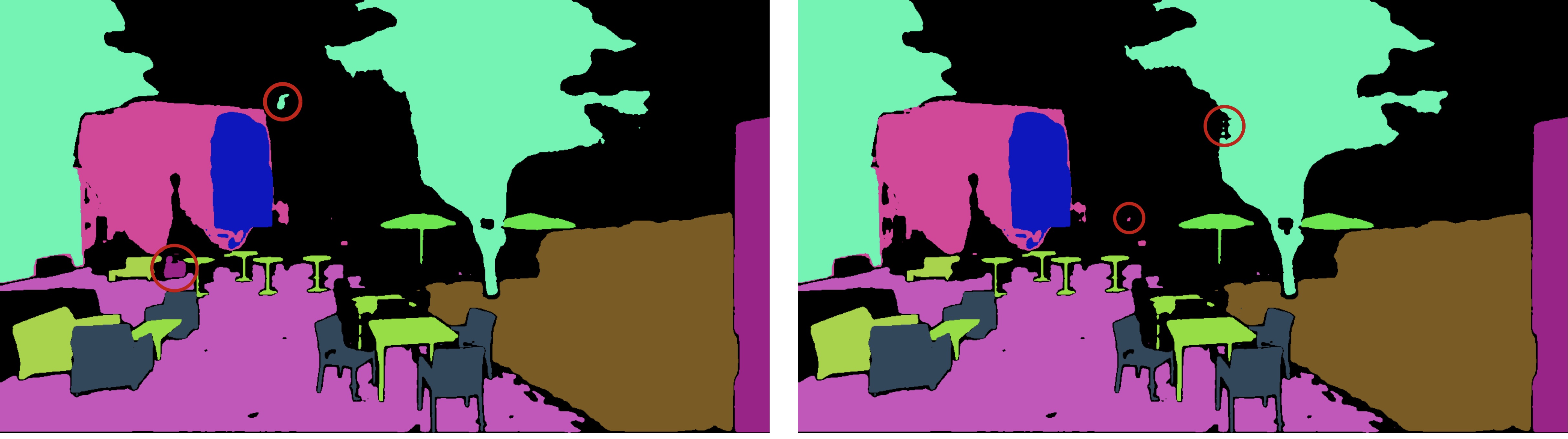}
    \hfill
    \caption{\textbf{Robustness of Grounded SAM to prompts.} Comparison of the semantic masks obtained using different prompts for the same image by Grounded-SAM model, showing the robustness of the model. On the right image, the additional prompts were \textit{"fire hydrant, person, car, Parking lot lines, Boat, Scooter, Dog, Bear, Cat"} along with the common prompts \textit{"Trees, Bushes, Benches, Tables, Chairs, Pavement, Buildings, Windows, Doors, Emergency call box, Umbrellas, Leaves, Grass"}}
    \label{fig:mask}
\end{figure*}

\begin{figure*}[htbp]
    \centering
    \includegraphics[width=\textwidth]{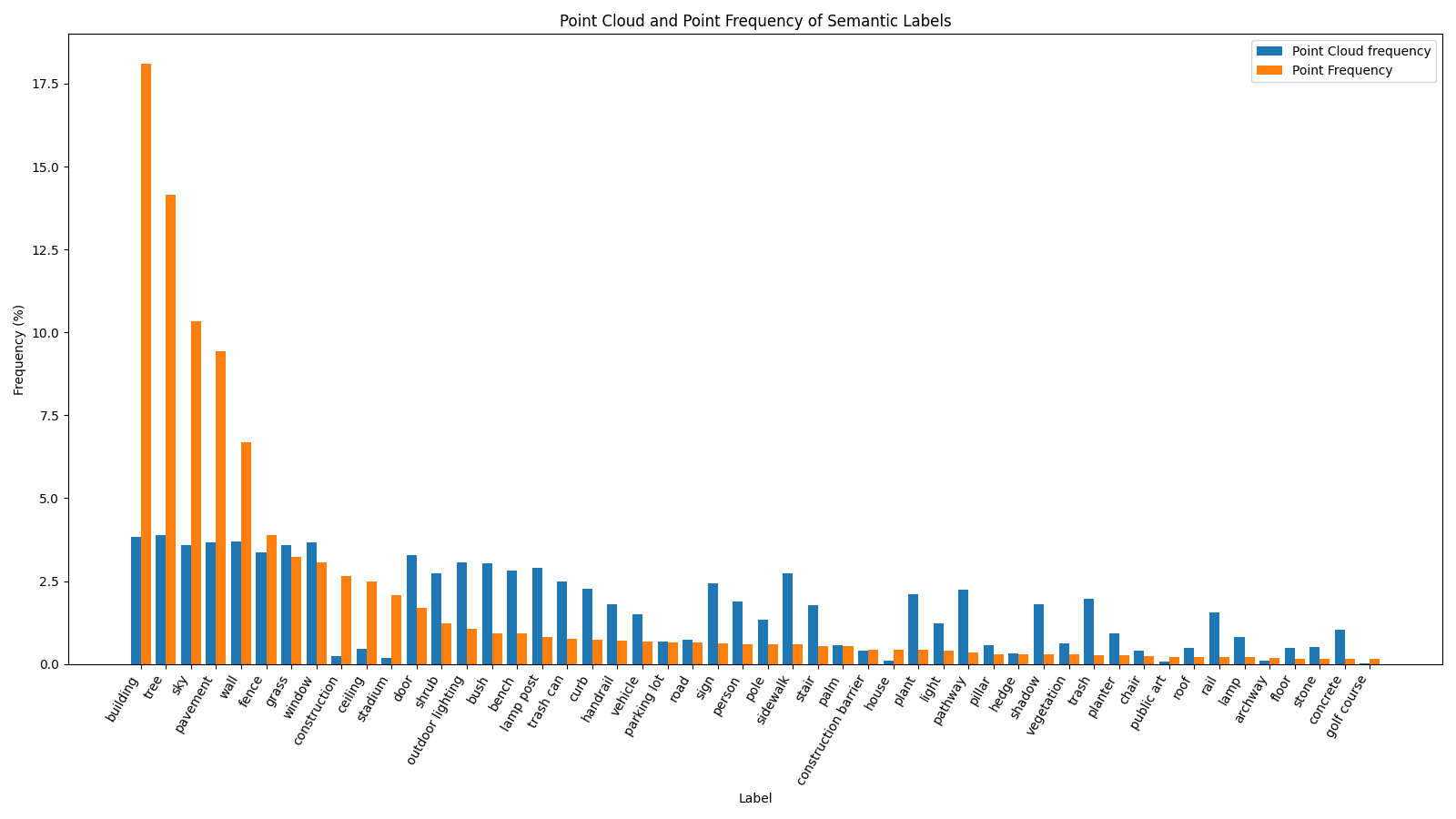}
    \caption{\textbf{Histogram of the semantic labels frequency in point cloud scans and points.} Top 50 frequently estimated semantic classes in points(orange), and correspoing point cloud scan frequency}
    \label{fig:frequency}
\end{figure*}

After we obtain the candidate labels, for equally spaced subset of images, we use those labels as an input to the Grounded-SAM model \cite{DBLP:journals/corr/abs-2401-14159} to detect and segment the image by pixel. Since we are using a differential-drive robot that can potentially rotate left or right, images may look very different quite rapidly, so we merge the five image labels from GPT-4 and pass to next step.
After conducting our experiments, we found that the presence of unrelated labels (not visually represented in the images) does not significantly influence the results of Grounded-SAM. This observation is reflected in Figure \ref{fig:mask} and Table \ref{tab:prompt_acc} through the percentage of incorrect pixel labels in the masks of 2 images. We show the top 50 frequent objects and their pixel percentage in images of our dataset in Figure \ref{fig:frequency}.

\subsection{Post-processing after Grounded-SAM}
Grounded-SAM's output is not always using the same vocabulary as our input labels, e.g., one may prompt it for 'vehicle' but  obtain a segmented 'car'. It may also generate meaningless words  or words having similar meaning. To address this, we perform clustering and categorization as in section {4.1} again to merge all similar labels. Additionally, we manually merge and remove some words. Ultimately, we obtain 267 labels and 12 categories (Table \ref{tab:category}).

\begin{table}[h!]
    \centering
        \centering
        \begin{tabular}{ccc}
        \toprule
        Additional prompts & Incorrect pixel labels \\
        \midrule
        1 & 0.23\%  \\
        2 & 0.63\%  \\
        3 & 0.63\%  \\
        10 & 0.92\%  \\
        \bottomrule
        \newline
        \end{tabular}
    \caption{\textbf{Percentage of incorrect pixel labels}. Quantitative measures to show robustness through the change in the percentage of incorrect pixel labels with additional prompts. Note that this table in relation with the above Figure \ref{fig:mask}
    }
    \label{tab:prompt_acc}
\end{table}

\subsection{Projecting 2D semantic masks to 3D pointcloud}
From the LIDAR data, we reconstruct 3D trajectories of the robot throughout the dataset. Essentially, we compute a pose transformation for each LiDAR scan in the dataset. We then interpolate the LiDAR poses to the camera images using the extrinsic parameters corresponding to the transformation of each camera with respect to the LiDAR sensor. This results in a pose estimate for every camera image in the dataset.

By utilizing the semantic map of every image obtained from Grounded SAM, we use ground truth camera intrinsics and extrinsics to accurately project 3D point clouds onto 2D images, following equation (1). Here, $(X,Y,Z)$ represents the world coordinates of a point, while $(x,y)$ denotes the coordinates of the point projected onto the image plane, measured in pixels. $r$ and $t$ are rotation and translation. $c_x,c_y$ represents the principal point, and $f_x,f_y$ are the focal lengths in pixels.  Subsequently, we align the 2D and 3D points to assign labels to the 3D points.

\begin{equation}
\begin{pmatrix}
x \\
y \\
1
\end{pmatrix} \sim
\begin{pmatrix}
f_x & 0 & c_x \\
0 & f_y & c_y \\
0 & 0 & 1
\end{pmatrix}
\begin{pmatrix}
r_{11} & r_{12} & r_{13} & t_1 \\
r_{21} & r_{22} & r_{23} & t_2 \\
r_{31} & r_{32} & r_{33} & t_3
\end{pmatrix}
\begin{pmatrix}
X \\
Y \\
Z \\
1
\end{pmatrix}
\end{equation}

Considering the presence of moving objects and calibration errors, there may be some offset for each projection. To reduce erroneous labels, we run DBSCAN clustering \cite{DBLP:conf/kdd/EsterKSX96} on each label projection to check whether the 3D points projected belong to a single cluster. If they do not, we only label the cluster with the most points.

\subsection{Released data}
We release the raw \href{https://sites.google.com/view/uscilab3d/}{ROS Bagfiles}, and  extracted images, point cloud files, COLMAP \cite{schoenberger2016sfm} poses and sparse reconstructions. The raw data consists of a set of sequences, each of which is collected during a specific data recording session. To make the data more manageable, we divide each session into different subsequences or {\em "sectors"}, with each sector consisting of 1250 images and roughly 167 point cloud scans.
In addition, we conducted face detection and applied blurring techniques to ensure privacy protection on campus.

\textbf{Multi-view images}
Each image is named according to the convention \texttt{cam[id]-[timestamp].jpg}. We estimate synchronized timestamps for all images within a sector, using the method mentioned in section 3.3. The wide field of view (FoV) of 90 degrees for each of the five cameras results in significant overlap between their respective images, as depicted in Figure \ref{fig:overlap}. This substantial overlap ensures more robust Structure from Motion (SfM) reconstruction. By having multiple views of the same scene, the SfM algorithm can triangulate feature points more accurately, leading to a more precise reconstruction of the 3D environment. This overlap also aids in improving the accuracy of semantic labelling. By leveraging overlapping information from multiple viewpoints, inconsistencies or errors in semantic annotations of 3D points from 2D-pixel maps can be identified and rectified through cross-validation. This double-checking mechanism helps to enhance the reliability of semantic labels assigned to objects in the scene.

\textbf{Semantic instances and masks for images}
In addition to the raw image data, we also provide semantic labels and label masks generated by Grounded-SAM for each image in the dataset. These labels offer valuable insights into the semantic understanding of the scene, allowing researchers to perform tasks such as semantic segmentation and object detection.

\textbf{Semantically annotated 3D point cloud streams}
As mentioned before, the pointcloud streams are captured at 10Hz. Similar to KITTI Semantic \cite{behley2019iccv}, we extract each of the pointcloud scans and annotate the 3D points by assigning semantic labels to individual points based on the closest image's label, using the method outlined in section 4.3. The color and corresponding label for each point are saved in a JSON file named \texttt{labels.json}, ensuring easy access and interpretation of the semantic annotations.

\textbf{Semantically annotated point clouds}
In addition to the individual semantic annotated point cloud scans, we have processed each session's point cloud data using LeGO-LOAM \cite{DBLP:conf/iros/ShanE18} to generate a merged point cloud for each sector (area corresponding to the segments of a trajectory). We mention the statistics of the distribution of points in each of the point cloud scans and the merged point clouds in the supplemental material. Unlike the point cloud scans, sector-based point clouds have more points and offer a comprehensive overview of the semantic annotated scene. Through these semantic point clouds, researchers can gain deeper insights into the semantic structure and composition of the environment.

\textbf{Pose annotations for images.} We release interpolated poses from LeGO-LOAM, and COLMAP Structure from Motion (SfM) \cite{schoenberger2016sfm}. The COLMAP SfM results can serve as inputs for some generative model like NeRF or 3D Gaussian Splatting. Further, by utilizing the poses computed by COLMAP, we aim to improve the precision of our annotations given the different sampling rates of the LiDAR (10Hz) and cameras (15Hz). This alignment is crucial for accurately projecting semantic labels onto the 3D points based on the information extracted from the images. We are currently investigating how to best merge the LiDAR and COLMAP poses, likely resulting in a unified set of poses indexed non-uniformly in time, for each image and for each point cloud. We expect that these unified poses will be released with the next version our dataset.

\textbf{Robotic dataset for visual navigation.}
Our dataset comprises diverse sequences captured within a university environment, reflecting a range of real-world scenarios. Leveraging the compact form factor of our robot, we collected data across a variety of settings including roads, outdoor lobbies, ramps, and other typical campus landscapes. This dataset is particularly valuable for applications in visual navigation and is integrated into the comprehensive Open X-Embodiment dataset \cite{DBLP:journals/corr/abs-2310-08864}.

\section{Benchmarks}

\subsection{Evaluation on Novel View Synthesis}
We examine the current state-of-the-art (SOTA) Novel View Synthesis methods on several datasets: USCILab3D, ETH3D \cite{DBLP:conf/cvpr/SchopsSGSSPG17}, Mip-NeRF360 \cite{DBLP:journals/corr/abs-2111-12077}, Tanks\&Temples \cite{DBLP:journals/tog/HedmanPPFDB18}, and Deep Blending \cite{DBLP:journals/tog/HedmanPPFDB18}. For each dataset, we run 3D Gaussian Splatting and evaluate the generated image quality using PSNR, SSIM, and L-PIPS metrics. For each scene, we use 7/8 of the data as the training set and 1/8 as the test set, then calculate the average result for each scene. Considering the large size of our dataset, we randomly extract one sector from each session to compute the average result.

Our dataset achieves superior PSNR, SSIM, and the best L-PIPS performance compared to other datasets (Table \ref{tab:comparison}). Among these datasets, ours is the only one that provides large-scale scenes, making it suitable for a wider range of applications, such as simulators \cite{bao2024realworld}.

\begin{table}[h!]
    \centering
    \begin{tabular}{lcccccc}
        \toprule
        & \textbf{PSNR} $\uparrow$ & \textbf{SSIM} $\uparrow$ & \textbf{LPIPS} $\downarrow$ & \textbf{Resolution} $\downarrow$  & \textbf{interation} \\
        \midrule
        USCILab3D (ours) & \cellcolor{orange!25}26.02 & \cellcolor{orange!25}0.86 & \cellcolor{red!25}0.20 & 1280 × 720 & 7000\\
        ETH3D\cite{DBLP:conf/cvpr/SchopsSGSSPG17} & 21.25  & \cellcolor{yellow!25}0.83  & \cellcolor{yellow!25}0.27 & 6048 × 4032 & 7000\\
        Tanks\&Temples \cite{DBLP:journals/tog/KnapitschPZK17}& 21.20 & 0.77 & 0.28 & 980 x 540 & 7000\\
        Mip-NeRF360\cite{DBLP:journals/corr/abs-2111-12077} & \cellcolor{yellow!25}25.19 & 0.75 & \cellcolor{orange!25}0.25 & 1256 x 828 & 7000\\
        Deep Blending\cite{DBLP:journals/tog/HedmanPPFDB18} & \cellcolor{red!25} 27.01 & \cellcolor{red!25} 0.87 & 0.32 & 1332 x 876 & 7000\\
        \bottomrule
    \end{tabular}
    \newline
    \newline
    \caption{\textbf{Performance comparison of 3D Gaussian splatting on different datasets.} Our dataset achieves superior performance compared to other datasets. Although Deep Blending demonstrates a higher PSNR, it only contains 2.6K images.}
    \label{tab:comparison}
\end{table}

\subsection{Evaluation on Semantic Segmentation and Completion}
We also evaluate our dataset using key tasks: semantic segmentation, panoptic segmentation, and semantic scene completion. Semantic segmentation is crucial for understanding and labeling every point in a 3D point cloud with a specific class, providing detailed insights into the composition of the scene. Panoptic segmentation extends this by not only classifying each point but also distinguishing between different instances of the same class. This is particularly valuable for environments with multiple similar objects, enhancing the dataset's utility in more complex and dynamic scenarios. Lastly, semantic scene completion involves predicting the complete geometry and semantics of a scene, including occluded and unobserved regions. This task is vital for creating comprehensive and accurate representations of environments, which is indispensable for advanced applications in augmented reality and spatial analysis. We have included the results in the supplemental material.

\section{Caveats}

Thus far, our annotations have been machine-generated using the latest foundation models. Although this may pose a few risks, nevertheless, to the best of our knowledge, our method is the first of its kind to annotate 3D point clouds using image and text based foundational models without any manual intervention. Casual inspection by authors suggests that the annotations are indeed of high quality. However, we plan to validate them by hiring a group of human annotators to inspect and possibly correct a fraction of the machine-generated annotations. We expects that this will be completed by the time of publication.

\section{Discussion and Conclusion}

In this paper, we introduced the USCILab3D dataset, a comprehensive outdoor 3D dataset designed to address the limitations of existing datasets in the domain of 3D scene understanding and navigation. Our dataset offers a diverse array of complex intersections and outdoor scenes meticulously collected across the USC University Park campus. With approximately 10 million images and 1.5 million dense point cloud scans, our dataset prioritizes intricate areas, enabling more precise 3D labelling and facilitating a broader spectrum of 3D vision tasks.

Moving forward, we believe that the USCILab3D dataset will serve as a valuable resource for researchers and practitioners across various domains, including computer vision, robotics, and machine learning. We anticipate that the dataset will stimulate further advancements in 3D vision-based models and foster the development of robust algorithms capable of tackling real-world challenges in outdoor environments.

\section{Acknowledgments}
This work was supported by the National Science Foundation (award 2318101), C-BRIC (one of six centers in JUMP, a Semiconductor Research Corporation (SRC) program sponsored by DARPA) and the Army Research Office (W911NF2020053). The authors affirm that the views expressed herein are solely their own, and do not represent the views of the United States government or any agency thereof.

\newpage

\section*{Checklist}

\begin{enumerate}

\item For all authors...
\begin{enumerate}
  \item Do the main claims made in the abstract and introduction accurately reflect the paper's contributions and scope?
    \answerYes{}
  \item Did you describe the limitations of your work?
    \answerYes{} See Section6 : Caveats
  \item Did you discuss any potential negative societal impacts of your work?
    \answerNA{}
  \item Have you read the ethics review guidelines and ensured that your paper conforms to them?
    \answerYes{}
\end{enumerate}

\item If you are including theoretical results...
\begin{enumerate}
  \item Did you state the full set of assumptions of all theoretical results?
    \answerNA{}
	\item Did you include complete proofs of all theoretical results?
    \answerNA{}
\end{enumerate}

\item If you ran experiments (e.g. for benchmarks)...
\begin{enumerate}
  \item Did you include the code, data, and instructions needed to reproduce the main experimental results (either in the supplemental material or as a URL)?
    \answerYes{} In our website we provide data and code.
  \item Did you specify all the training details (e.g., data splits, hyperparameters, how they were chosen)?
    \answerYes{}  In the supplemental material.
	\item Did you report error bars (e.g., with respect to the random seed after running experiments multiple times)?
    \answerYes{}
	\item Did you include the total amount of compute and the type of resources used (e.g., type of GPUs, internal cluster, or cloud provider)?
    \answerYes{}  In the supplemental material.
\end{enumerate}

\item If you are using existing assets (e.g., code, data, models) or curating/releasing new assets...
\begin{enumerate}
  \item If your work uses existing assets, did you cite the creators?
    \answerYes{}
  \item Did you mention the license of the assets?
    \answerYes{} In URL
  \item Did you include any new assets either in the supplemental material or as a URL?
    \answerYes{}
  \item Did you discuss whether and how consent was obtained from people whose data you're using/curating?
    \answerNA{}
  \item Did you discuss whether the data you are using/curating contains personally identifiable information or offensive content?
    \answerYes{} In section 4.
\end{enumerate}

\item If you used crowdsourcing or conducted research with human subjects...
\begin{enumerate}
  \item Did you include the full text of instructions given to participants and screenshots, if applicable?
    \answerNA{}
  \item Did you describe any potential participant risks, with links to Institutional Review Board (IRB) approvals, if applicable?
    \answerNA{}
  \item Did you include the estimated hourly wage paid to participants and the total amount spent on participant compensation?
    \answerNA{}
\end{enumerate}

\end{enumerate}

\end{document}


\maketitle

\section{Additional Implementation Details}

\subsection{Camera and LiDAR Calibration}
We printed a checkerboard with a 9x10 grid of blocks, each measuring 87 mm x 87 mm. The calibration distance ranged from 1.3 m to 3 m. MATLAB software was used to run the calibration algorithm.

\section{Additional Experiment details}

For all the experiments for benchmark, we used a Core-10 desktop with 64-96 GB of memory and 1 3090-Ti GPU.

\subsection{Model architectures and Hyperparameters}

\begin{table}[ht]
\centering
\begin{tabular}{ll}
\toprule
\textbf{Parameter} & \textbf{Value} \\
\midrule
Model & Grounded-SAM \\
grounded\_checkpoint & groundingdino\_swint\_ogc.pth \\
sam\_checkpoint & sam\_vit\_h\_4b8939.pth \\
box\_threshold & 0.18 \\
text\_threshold & 0.15 \\
\bottomrule
\end{tabular}
\vspace{3mm}
\caption{Parameters for the Grounded-SAM model}
\label{tab:grounded_sam_parameters}
\end{table}

\begin{table}[ht]
\centering
\begin{tabular}{ll}
\toprule
\textbf{Parameter} & \textbf{Value} \\
\midrule
Model Architecture & cylinder\_asym \\
Output Shape & 256 $\times$ 256 $\times$ 32 \\
Output Feature Dimension (out\_fea\_dim) & 256 \\
Number of Classes (num\_class) & 6 \\
Use Normalization (use\_norm) & True \\
Initialization Size (init\_size) & 32 \\
Learning Rate & 0.001 \\
\bottomrule
\end{tabular}
\vspace{3mm}
\caption{Parameters for the Semantic Segmentation model}
\label{tab:seg_parameters}
\end{table}

\begin{table}[ht]
\centering
\begin{tabular}{ll}
\toprule
\textbf{Parameter} & \textbf{Value} \\
\midrule
Model Architecture & Panoptic-PolarNet \\
Test Batch Size & 2 \\
Val Batch Size & 2 \\
Test Batch size & 1 \\
post proc threshold & 0.1 \\
post proc nms kernel & 5 \\
post proc top k & 100 \\
center loss & MSE \\
offset loss & L1 \\
center loss weight & 100 \\
offset loss weight & 10 \\
enable SAP & True \\
SAP start epoch & 30 \\
SAP rate & 0.01 \\

\bottomrule
\end{tabular}
\vspace{3mm}
\caption{Parameters for Panoptic Segmentation model}
\label{tab:complete_parameters}
\end{table}

\begin{table}[ht]
\centering
\begin{tabular}{ll}
\toprule
\textbf{Parameter} & \textbf{Value(s)} \\
\midrule
Model Architecture & 4D-StOP \\
Learning Rate & 0.0005 \\
Momentum & 0.98 \\
Stride & 1 \\
Max in points & 5000 \\
Sampling & importance \\
Decay Sampling & None \\
Input Threads & 16 \\
Checkpoint Gap & 100 \\
\bottomrule
\end{tabular}
\vspace{3mm}
\caption{Parameters for the 4D Panoptic Segmentation model}
\label{tab:4dpan_parameters}
\end{table}

\begin{table}[ht]
\centering
\begin{tabular}{ll}
\toprule
\textbf{Parameter} & \textbf{Value(s)} \\
\midrule
Model Architecture & MF-MOS \\
Learning Rate & 0.002 \\
Learning Rate Decay & 0.99 \\
Momentum & 0.9 \\
EpsilonW & 0.001 \\
Number of Input Scans & 8 \\
\bottomrule
\end{tabular}
\vspace{3mm}
\caption{Parameters for the Moving Object Segmentation model}
\label{tab:mov_parameters}
\end{table}

\subsection{Data for benchmark}
To construct the train and test dataset for the above experiments, we randomly selected the following dates for benchmarking: 2023\_07\_05, 2023\_07\_11, 2023\_08\_08. The train dataset comprised of the data from the first 2 dates and the test dataset comprised of the data from the last date.

\section{Baselines}
We use mean intersection-over-union (mIoU) percentages and intersection-over-union (IoU) percentages provided by SemanticKITTI website as the baseline to compare the models' performances on the SemanticKITTI dataset and our dataset. Table \ref{table:baselines} presents the mIoU percentages on various tasks, each with a model we would use in our experiments. The data is provided by the SemanticKITTI website.

\begin{table}[h!]
\centering
\begin{tabular}{l|c|c}
\hline
\textbf{Task} & \textbf{Model} & \textbf{mIoU (\%)} \\
\hline
Semantic Segmentation & Cylinder3D & 67.8 \\
Panoptic Segmentation & Panoptic-PolarNet & 59.5 \\
4D Panoptic Segmentation & 4D-StOP & 58.8 \\
\hline
\end{tabular}
\vspace{3mm}
\caption {Models of various tasks used in our experiments and their performances on SemanticKITTI}
\label{table:baselines}
\end{table}

\section{Benchmark}
We divide the 267 labels to 6 and 11 categories and produce benchmark scores on these two sets of categories.
\subsection{Semantic Segmentation}
\textbf{Tasks}
In semantic segmentation of point clouds, we want to infer the label of each three-dimensional point. Therefore, the input to all evaluated methods is a list of coordinates of the three-dimensional points along with their remission, i.e., the strength of the reflected laser beam which depends on the properties of the surface that was hit. Each method should then output a label for each point of a scan, i.e., one full turn of the rotating LiDAR sensor.

\textbf{Metrics}
To assess the labeling performance, we used mean Jaccard Index or mean intersection-over-union (mIoU) metric over all classes, given by
\begin{equation}
\text{mIoU} = \frac{1}{C} \sum_{c=1}^{C} \frac{TP_c}{TP_c + FP_c + FN_c},
\end{equation}
where $TP_c$, $FP_c$, and $FN_c$ correspond to the number of true positive, false positive, and false negative predictions for class $c$, and $C$ is the number of classes.

\textbf{Method}
The segmentation is performed using Cylinder3D with batch size for training is 2, and the batch size for test is 1, trained over 200 epoches..

\textbf{Result}
Table \ref{table:seg11} presents the mean intersection-over-union (mIoU) percentages for various categories in our dataset. The results reveal a significant variance in performance across different categories. Notably, 'Structure' and 'Ground' both achieved high mIoU at $89.10\%$ and $90.12\%$,  'Nature' show slightly lower mIoU with value $85.03\%$. The rest are 'Vehicle', 'General Objects' and 'Sidewalk Objects' with values of $72.06\%$, $57.66\%$ and $54.16\%$, respectively, and the model is still able to distinguish the categories with relative high mIoU. The overall average mIoU is $74.69\%$, which points to a significant gap in achieving high accuracy across all categories.

\begin{table}[h!]
\centering
\begin{tabular}{l|c}
\hline
\textbf{Category} & \textbf{mIoU (\%)} \\
\hline
Vehicle & 72.06 \\
Nature & 85.03 \\
Ground & 90.12 \\
Structure & 89.10 \\
Sidewalk Objects & 54.16 \\
General Objects & 57.66 \\
\hline
Average & 74.69 \\
\hline
\end{tabular}
\vspace{3mm}
\caption{Mean Intersection over Union (mIoU) percentages of 6 major categories for semantic segmentation task.}
\label{table:seg11}
\end{table}

\subsection{Panoptic Segmentation}
\textbf{Tasks}
In panoptic segmentation of point clouds, we want to infer the label of each three-dimensional point and the instance of so-called thing classes. Therefore, the input to all evaluated methods is a list of coordinates of the three-dimensional points along with their remission, i.e., the strength of the reflected laser beam which depends on the properties of the surface that was hit. Each method should then output a label for each point of a scan, i.e., one full turn of the rotating LiDAR sensor.

\textbf{Metrics}
We use the panoptic quality (PQ) proposed by Kirillov et al. defined by
\begin{equation}
\frac{1}{C} \sum_{c=1}^{C} \frac{\sum_{(S, \hat{S}) \in \text{TP}_c} \text{IoU}(S, \hat{S})}{|\text{TP}_c| + \frac{1}{2}|\text{FP}_c| + \frac{1}{2}|\text{FN}_c|}
\end{equation}
where $TP_c$, $FP_c$, and $FN_c$ correspond to the number of true positive, false positive, and false negative predictions for class $c$, and $C$ is the number of classes. A match between segments is a true positive if their IoU (intersection-over-union) is larger than 0.5. To account for segments of stuff classes that have multiple connected components, Porzi et al. proposed a modified metric PQ† that uses just the IoU for stuff classes without distinguishing between different segments.

\textbf{Method}
The completion is performed using Panoptic-PolarNet with batch size for training is 2, and the batch size for test is 2, trained over 50 epoches.

\textbf{Result} The results are shown in Table \ref{table:seg12}.
presents the mean intersection-over-union (mIoU) percentages for various categories in our dataset. The results reveal a significant variance in performance across different categories. Notably, 'Structure' achieved the highest mIoU at $60.37\%$,  'Nature', 'Ground', 'Sidewalk Objects' and 'Vehicle' show slightly lower mIoU values of $21.56\%$, $18.81\%$, $15.96\%$ and $14.70\%$, respectively. 'General Objects' category have the lowest mIoU, $0.88\%$, highlighting the difficulty in segmenting these less defined and diverse classes. The overall average mIoU is $22.046\%$. The ranking of the performance of each categories behave very similar to semantic segmentation, the reason is that the dataset contains a large portion of data that belongs to construction, while the other categories such as 'vehicle' and 'general objects' consists of a smaller portion of the dataset.

\begin{table}[h!]
\centering
\begin{tabular}{l|c}
\hline
\textbf{Category} & \textbf{mIoU (\%)} \\
\hline
Vehicle & 14.70 \\
Nature & 21.56 \\
Ground & 18.81 \\
Structure & 60.37 \\
Sidewalk Objects & 15.96 \\
General Objects & 0.88 \\
\hline
Average & 22.046 \\
\hline
\end{tabular}
\vspace{3mm}
\caption{Mean Intersection over Union (mIoU) percentages of 6 major categories for panoptic segmentation task.}
\label{table:seg12}
\end{table}

\subsection{4D Panoptic Segmentation}

\textbf{Task}
The task of 4D-panoptic segmentation is to assign a unique instance ID in addition to inferring the semantic label for each three-dimensional point in a sequence of scans (a scan is a full rotation of the LiDAR sensor). This allows instance segmentation and object tracking to be combined with semantic segmentation into a single task. The inputs of this task are coordinates of 3D-points and the remission of the corresponding points. The remission is the strength of the reflected laser beams, which depends on the surface they were reflected from. The output of the task should be, for each point, a semantic label and instance ID.

\textbf{Method}
We perform experiments of this task using 4D-StOP, a panoptic segmentation model for 4D LiDAR. The experiemts are conducted with batch size 8 for training, and batch size 1 for validation, pretrained over 800 epochs and trained over 300 epochs. While training for 300 epochs, the semantic segmentation parameters are frozen to learn high-quality geometric features. We conducted two experiments; in each experiment the dataset is divided into 17 and 6 categories, respectively, while all other hyperparameters remain the same.

\textbf{Metrics}
To assess the labeling performance, we used intersection-over-union (IoU) metric over all classes, given by
\begin{equation}
\text{IoU} = \frac{TP_c}{TP_c + FP_c + FN_c},
\end{equation}

\textbf{Result} Tables \ref{table:pan17} and \ref{table:pan6} present the intersection-over-union (IoU) percentages for various categories in our dataset. The dataset is divided into 17 and 6 categories, respectively. Among the categories, those related to structures and nature stands out with the highest IoUs across both experiments, indicating robust segmentation accuracy in identifying architectural elements, buildings, trees, and grass. Conversely, the 'Vehicle' category exhibit lower IoU values across both experiments, suggesting challenges in accurately segmenting vehicles. In some categories, such as 'Ground', the model performs better if the category is divided into more specific groups, such as 'Grass and Natural Ground' and 'Roads', as opposed to grouping anything related to ground as a single category.

\begin{table}[h!]
\centering
\begin{tabular}{l|c}
\hline
\textbf{Category} & \textbf{IoU (\%)} \\
\hline
Light & 0.00 \\
Barriers & 15.53 \\
Buildings and Structures & 59.53 \\
Statues & 0.07 \\
Objects & 5.33 \\
Furniture & 4.20 \\
Environment & 0.42 \\
Plants & 48.56 \\
Grass and Natural Ground & 40.89 \\
People & 0.81 \\
Vehicle & 0.00 \\
Roads & 45.67 \\
Road Signs & 0.00 \\
Drainage Covers & 0.00 \\
Sidewalks & 0.09 \\
Shadow & 0.00 \\
Water & 13.82 \\
\hline
Average & 38.01 \\
\hline
\end{tabular}
\vspace{3mm}
\caption{Intersection over Union (IoU) percentages for 17 categories on 4D Panoptic Segmentation.}
\label{table:pan17}
\end{table}

\begin{table}[h!]
\centering
\begin{tabular}{l|c}
\hline
\textbf{Category} & \textbf{IoU (\%)} \\
\hline
Vehicle & 0.00 \\
Nature & 49.07 \\
Ground & 2.55 \\
Structure & 74.62 \\
Sidewalk Objects & 73.80 \\
General Objects & 4.95 \\
\hline
Average & 34.17 \\
\hline
\end{tabular}
\vspace{3mm}
\caption{Intersection over Union (IoU) percentages for 6 categories on 4D Panoptic Segmentation.}
\label{table:pan6}
\end{table}

\subsection{Moving Object Segmentation}

\textbf{Task}
The task of moving object segmentation is to assign a motion label for each three-dimensional point in a scan (a full rotation of the LiDAR sensor). The inputs of this task are coordinates of 3D-points and the remission of the corresponding points. The remission is the strength of the reflected laser beams, which depends on the surface they were reflected from. The output of the task should be a motion label for each point in the scan. In this experiment, we set up the model to distinguish movable objects (for example, vehicles) from immovable ones (for example, structures). Due to limitations we did not conduct experiments on distinguishing moving objects.

\textbf{Method}
The experiment is performed using the MF-MOS model with batch size 4 for training, and the model is trained for 150 epochs.

\textbf{Metrics}
To assess the labeling performance, we used intersection-over-union (IoU) metric over all classes, given by
\begin{equation}
\text{IoU} = \frac{TP_c}{TP_c + FP_c + FN_c},
\end{equation}

\textbf{Result} Table \ref{table:mov} presents the intersection-over-union (IoU) percentages for immovable and movable categories. The IoU is high for immovable objects but very low for movable objects, suggesting that the model has trouble with identifying movable objects when the objects are not actually moving.

\begin{table}[h!]
\centering
\begin{tabular}{l|c}
\hline
\textbf{Category} & \textbf{IoU (\%)} \\
\hline
Immovable & 84.75 \\
Movable & 2.49 \\
\hline
Average & 43.62 \\
\hline
\end{tabular}
\vspace{3mm}
\caption{Intersection over Union (mIoU) percentages on Moving Object Segmentation.}
\label{table:mov}
\end{table}

Overall, the performance across these tasks underscores the challenges posed by our dataset's complexity, with 267 label categories condensed into 6 predicted categories. The categorization decision may have affected the model's ability to distinguish finer details within each category. With our dataset, future work can focus on improving the model's capacity to handle such diverse and complex categories, potentially by incorporating more sophisticated network architectures or additional data augmentation techniques. Besides that, although all categories in the dataset consists of many data points, but the ratio between different categories can have significant difference, for example, the data points of building and tree are the two most frequency classes in the dataset, this explain why the mIoU of "Structure" and "Nature" are higher than the others. The future work will include using the resampling techniques and class weighting to overcome the imbalance issue in the dataset.

\section{Additional Dataset details}

\subsection{Dataset Source}

The raw data, processed data, and framework code can be found on our \href{https://sites.google.com/view/uscilab3d/}{website}.

\subsection{Motivation}
The dataset was created to enable research on 3D computer vision tasks, including large-scale 3D reconstruction, and semantic point clouds tasks. Additionally, we developed a pipeline for automatic semantic labeling, which is essential for unsupervised large-scale data training.

The dataset pipeline was created by Kiran Lekkala and Henghui Bao at University of Southern California.

\subsection{Composition}
\subsubsection{Metadata}
The metadata consists of bag files, with each bag file corresponding to a session from one camera. Each camera's bag file contains the Velodyne LiDAR information. The file All\_Sessions.txt records the date of each session and the names of the five bag files.

\subsubsection{Processed data}
The format of processed data is outlined on the \href{https://sites.google.com/view/uscilab3d/}{website}.

\subsection{Maintenance}
The dataset will be available for download from our server and Google Drive. It will be continuously updated with more accurate labels and additional data. For any inquiries, please contact klekkala@usc.edu. If you wish to contribute to the dataset, please reach out to the original authors.

\subsection{Distribution}
The dataset was released in 2024 without a DOI and publicly available on the internet and distributed on our \href{https://sites.google.com/view/uscilab3d/}{website}.

\subsection{License}
Our dataset follows the CC BY 4.0 license.